\documentclass[letterpaper]{article} 
\usepackage{aaai2027}  
\usepackage[hyphens]{url}  
\usepackage{graphicx} 
\usepackage{natbib}  
\usepackage{caption} 
\usepackage{algorithm}
\usepackage{algorithmic}

\usepackage{subfigure}
\usepackage{newfloat}
\usepackage{amssymb}
\usepackage{amsmath}
\usepackage{listings}
\usepackage{multirow}
\usepackage{newfloat}
\usepackage{listings}
\DeclareCaptionStyle{ruled}{labelfont=normalfont,labelsep=colon,strut=off} 
\floatstyle{ruled}
\newfloat{listing}{tb}{lst}{}
\floatname{listing}{Listing}

\usepackage{booktabs}

\title{CoDriveD2T: A Decision-to-Trajectory Grounding Framework for LLM-Based Cooperative Autonomous Driving}
\author{
    Zhe Huang \textsuperscript{\rm 1},
    Zhaoxin Fan\textsuperscript{\rm 2}\corresponding,
    Yongcai Wang \textsuperscript{\rm 3},
    Shuo Wang \textsuperscript{\rm 3},
    Kejian Wu \textsuperscript{\rm 4},
    Xuan Zhao \textsuperscript{\rm 1},
    Lei Wang \textsuperscript{\rm 5}
}
\affiliations{
    \textsuperscript{\rm 1} Chang'an University, China \\
    \textsuperscript{\rm 2} Beijing Advanced Innovation Center for Future Blockchain and Privacy Computing, School of Artificial Intelligence, Beihang University, China \\
    \textsuperscript{\rm 3} The School of information, Renmin University of China, Beijing, China. 
    \textsuperscript{\rm 4} Xreal \\
    \textsuperscript{\rm 5} The School of Computing and Information Technology, University of Wollongong, NSW, Australia

}

\begin{document}

\maketitle

\begin{abstract}
Large language models (LLMs) provide a promising semantic interface for cooperative autonomous driving by enabling vehicles to negotiate high-level intentions in complex traffic scenarios. However, existing LLM-based driving systems still exhibit a consensus-to-execution gap.  Consensus decisions specify the intended behavior but lack explicit stage-wise alignment with future trajectories and consequently provide limited guidance on how the waypoints should evolve. Moreover, language-level decisions could overlook vehicle dynamics, and this hinders high-level consensus from being faithfully and safely translated by the low-level planner into continuous and executable trajectories.
To address these challenges, we propose CoDriveD2T, a decision-to-trajectory grounding framework for cooperative autonomous driving. CoDriveD2T consists of three novel components, including (i) the LLM-based Consensus Decision Making (LCDM) module that generates driving decisions through negotiation and incorporates vehicle dynamics knowledge to reduce the risk of unsafe consensus;
(ii) the Ordered Boundary Alignment (OBA) module that predicts the boundaries of different kinematic stages of the future waypoint sequence and aligns high-level decision semantics with these stages, respectively; and (iii) the Semantics-guided Trajectory Refinement (STR) module that further injects the aligned semantic guidance into the trajectory refinement process, guiding how the base waypoint sequence should be refined to realize the high-level consensus.
Experimental results demonstrate that CoDriveD2T consistently and  significantly outperforms existing approaches, achieving up to a 16.78\% improvement in driving score in challenging lane-changing scenarios.
\end{abstract}


\section{Introduction}

Cooperative autonomous driving has demonstrated clear advantages over single-vehicle intelligence, as multi-agent collaboration can mitigate individual perception limitations through information sharing and intention exchange, thereby improving traffic safety ~\cite{l1,wang2,huang,shuo1}. 
Recently, large language models (LLMs) have shown strong capabilities in scene understanding, reasoning, and multi-agent coordination, providing new opportunities for cooperative driving systems~\cite{CoDrivingLLM,CoDriving}. 

\begin{figure}[t]
\centering
\includegraphics[width=1\columnwidth]{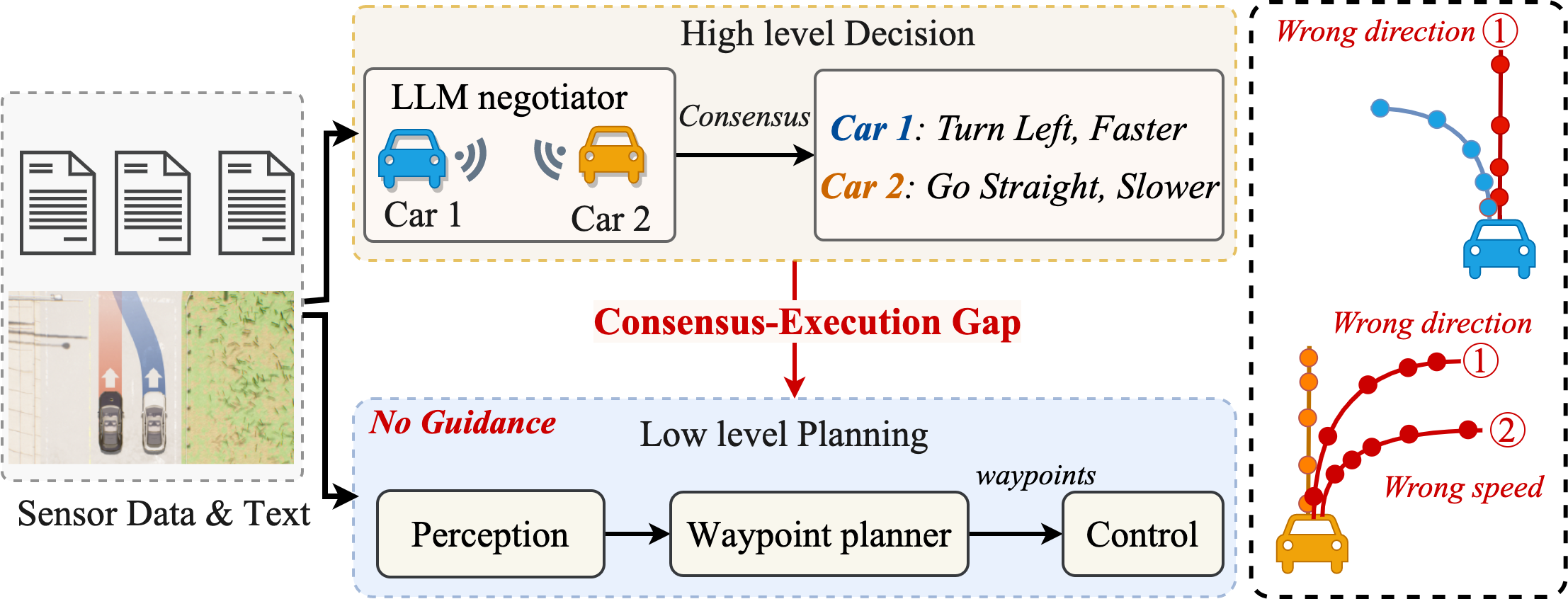} 
\caption{Illustration of Consensus-to-execution gap, causing \textcircled{1} incorrect directions or \textcircled{2} inconsistent speed changes. }
\label{Fig-Negotiate}
\end{figure}

Compared with traditional cooperative perception methods~\cite{where2comm}, LLM-based cooperative driving systems use language to negotiate high-level intentions and provide the resulting consensus as semantic guidance for downstream planning \cite{huang1}. 
For example,
CoLMDriver~\cite{colmdriver}   integrates LLM-based negotiation into an end-to-end cooperative driving pipeline. 
CoDrivingLLM~\cite{CoDrivingLLM} further develops interactive reasoning mechanisms for adaptive multi-agent cooperation.

Despite these advances, existing LLM-based cooperative driving systems still suffer from a pronounced consensus-to-execution gap.
Existing planners typically treat high-level decisions only as global semantic conditions, without explicit decision-to-trajectory grounding or waypoint-level execution guidance. As a result, the planner may ignore or only partially execute the negotiated intent. 
As illustrated in Fig.~\ref{Fig-Negotiate}, after reaching
language-level consensus, Car~1 is expected to accelerate and turn left, while Car~2 should decelerate and proceed straight.  However, without explicit grounding, the generated closed-loop trajectories may deviate from these intentions, resulting in incorrect driving directions or inconsistent speed changes.
Through systematic investigation, we identify that  this gap stems from two factors. First, consensus decisions are typically provided to the planner only as global semantic conditions. They are neither  \color{black} explicitly aligned with specific kinematic stages of the future trajectory \color{black} nor used to constrain how the waypoint sequence should evolve to realize the intended behavior. 
Consequently, the planner may ignore or only partially execute the high-level intention. 
Second, high-level consensus may overlook vehicle dynamics and execution constraints, such as inertia and braking distance. As a result, an apparently reasonable negotiated decision may still be unsafe during actual execution, leading to false-positive consensus characterized by high consensus but low safety.

Motivated by these findings, we propose CoDriveD2T, a decision-to-trajectory grounding framework for cooperative autonomous driving. 
Specifically, the LLM-based Consensus Decision Making (LCDM) module performs multi-round negotiation and  considers geometric safety and braking-aware safety, thereby addressing the problem of unsafe consensus.  
The Ordered Boundary Alignment (OBA) module associates high-level decision semantics with the corresponding kinematic  stages of the future waypoint sequence, thereby determining which trajectory segment each decision should guide and mitigating decision-to-trajectory misalignment. 
The Semantics-guided Trajectory Refinement (STR) module then converts the aligned semantics into residual waypoint adjustments, thereby determining how the trajectory should be modified to realize the negotiated consensus.
Unlike existing methods that treat negotiated decisions merely as global
planning conditions, CoDriveD2T explicitly models both stage-wise
decision-trajectory correspondence and waypoint-level refinement, thereby
ensuring faithful and safe trajectory execution.

We evaluate CoDriveD2T across challenging driving scenarios. Experimental results demonstrate that our method consistently outperforms existing baselines in  safety and success rate. 
Our main contributions are summarized as follows:

\begin{itemize}
\item We systematically investigate existing LLM-based cooperative driving frameworks and identify the factors of the consensus-to-execution gap. Based on these findings, we propose CoDriveD2T, a decision-to-trajectory grounding framework that transforms language-level consensus into safe, consistent, and executable multi-vehicle trajectories.
\item We design three novel components that jointly address unsafe consensus, decision-to-trajectory misalignment, and semantic execution inconsistency, namely the LCDM, OBA and STR modules, from the perspectives of decision reliability, decision-to-trajectory alignment, and trajectory execution, respectively.
\item The results demonstrate that CoDriveD2T consistently outperforms existing approaches across diverse driving scenarios, achieving substantial improvements in driving performance, particularly in challenging situations. 
\end{itemize}

\section{Related Works}
\subsection{End-to-end Autonomous Driving}

End-to-end autonomous driving frameworks aim to mitigate cascading errors among perception, prediction, and planning modules through joint optimization~\cite{TCP,shuo3}. UniAD~\cite{UniAD} and VAD~\cite{vad} pioneered unified driving architectures that directly infer future trajectories from sensor inputs, providing an integrated paradigm for autonomous driving. To further improve system stability, LAV \cite{LAV} learns driving policies from both experiences of the ego and surrounding vehicles.  TCP~\cite{TCP} jointly learns trajectory prediction and control actions, significantly enhancing low level control accuracy. 
However, such tightly coupled control prediction methods may still suffer from collision risks in complex scenarios.
To model more expressive driving behaviors, recent generative approaches formulate trajectory prediction as a distribution generation problem \cite{diffusiondrivev2,diffusiondrive}. Meanwhile, RAD~\cite{rad} introduces closed loop optimization to reduce the discrepancy between open-loop training and real-world deployment. 
Despite these advances, most end-to-end autonomous driving frameworks still lack high-level reasoning capabilities when handling unseen or complex scenarios. This limitation highlights the importance of integrating LLMs into autonomous driving systems to enable more controllable and interpretable decision-making.

\subsection{LLM-based Autonomous Driving}
LLMs have been widely explored in autonomous driving for tasks such as decision making, scene understanding, and data generation~\cite{llm5,shuo2}.
Early studies leveraged language models for scene understanding through question answering~\cite{dynrsl,drivegpt4}. Recent works further integrated planning capabilities into Driving LLMs to generate trajectories ~\cite{senna,diffvla}. More recently, LLMs have been extended to multi-vehicle cooperative driving, where vehicles negotiate high-level intentions through language to guide downstream planning. CoDrivingLLM~\cite{CoDrivingLLM} introduces a language-based negotiation mechanism for resolving inter-vehicle conflicts. 
Among existing methods, CoLMDriver~\cite{colmdriver} is  most closely related to our work, as it integrates LLM-based negotiation with trajectory planning and control. It has demonstrated the promising performance of this research.
However, CoLMDriver treats negotiated decisions mainly as a global semantic condition for trajectory generation, without explicitly aligning decision semantics with different trajectory stages or providing waypoint-level execution guidance. Consequently, the trajectories may not fully reflect the negotiated intentions. In contrast, the proposed CoDriveD2T  addresses decision-to-trajectory grounding by aligning decision semantics with trajectory stages and refining waypoints under the aligned guidance.

\section{Our Investigation}
\color{black}
Consider $N$ collaborators in the scene.  Let $X_i$ and $G_i$ denote the observation and destination of the $i$-th agent, respectively.
$M_{i \rightarrow j}$ denotes the message sent from agent $i$ to agent $j$. Following the literature \cite{colmdriver},
an LLM-based trajectory generation pipeline can usually  be formulated as:
\begin{subequations}
\begin{align}
F_i, T_{i}&=\Phi_{enc} \left( X_{i},G_{i},M_{i \rightarrow j} \right) ,\\
D_i &= \Phi_{\mathrm{nego}}(T_i),\\
P_{i}, H_i &=  \Phi_{traj} \left(D_i, F_i \right) 
\end{align}
\end{subequations}

\begin{figure*}[t]
\centering
\includegraphics[width=2\columnwidth]{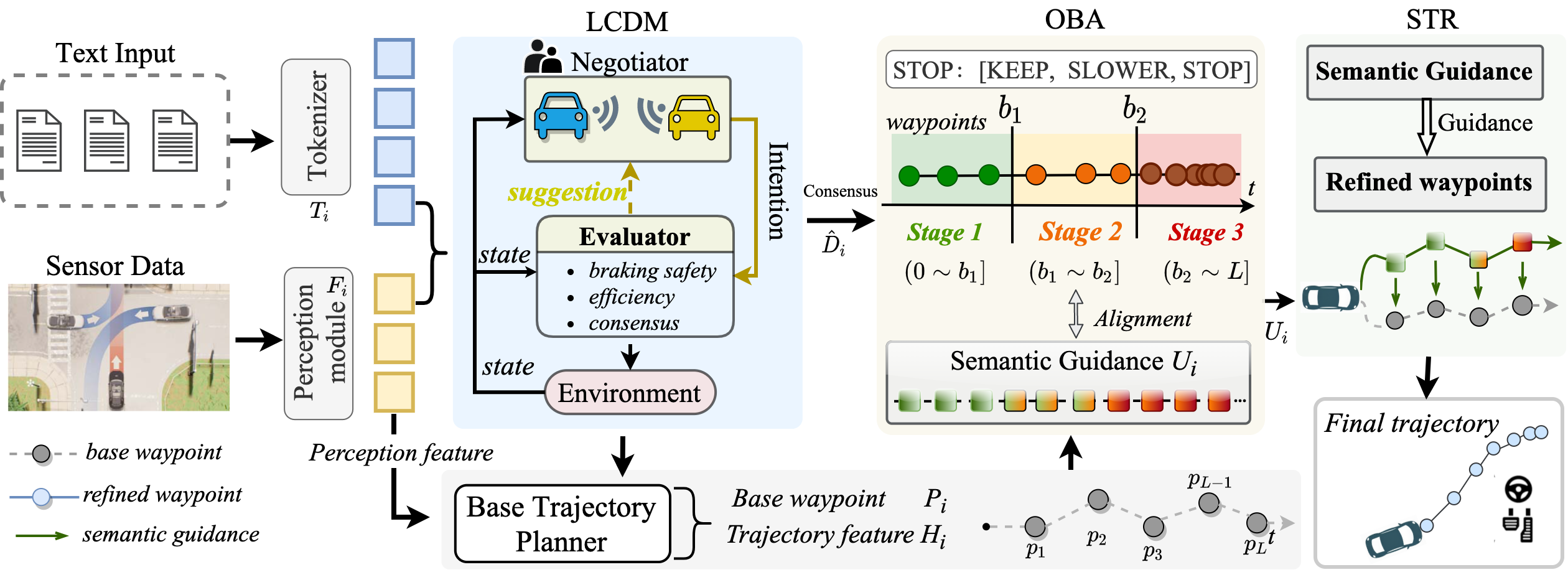} 
\caption{Overall architecture of CoDriveD2T. LCDM generates safe consensus decisions, OBA aligns decision semantics with trajectory stages; and STR refines trajectories with semantic guidance to achieve executable execution.}
\label{Fig-all}
\end{figure*}

\color{black}
For each agent $i$, the multimodal input encoding pipeline $\Phi_{enc}(\cdot)$ processes $X_i$, $G_i$, and  $M_{i \rightarrow j}$ to
produce the perception feature $F_i$ and semantic interaction representation $T_i$. Then the negotiation module $\Phi_{\mathrm{nego}}(\cdot)$ generates a  consensus decision $D_i$ from $T_i$ by using LLM. Finally, the trajectory planner $\Phi_{\mathrm{traj}}(\cdot)$ conditions on $F_i$ and $D_i$ to predict the trajectory feature $H_i$ and the future waypoint sequence $P_i$. As analyzed in the previous sections, directly providing $D_i$ as a semantic condition is insufficient to ensure faithful trajectory execution, resulting in the consensus-to-execution gap. \color{black}


To understand  the consensus-to-execution gap, we conduct diagnostic studies from two perspectives: decision safety and execution consistency.
First, we compute the consensus score during negotiation and
the safety score during closed-loop execution, and analyze their distribution relationship. As shown in the left panel of Fig.~\ref{fig_d}, many decisions achieve high consensus scores but obtain low safety scores during execution. This indicates that language-level agreement alone does not guarantee physically feasible and safe behaviors, resulting in false-positive consensus.
Second, we investigate whether high-level decisions are faithfully executed by the low-level planner. 
We analyze the distributions of relative speed ratios under different speed decisions, where the density represents the likelihood of different execution responses under a given decision condition. Ideally, different speed decisions should produce well-separated response distributions. However, as shown in the right panel of Fig.~\ref{fig_d}, the four distributions exhibit significant overlap, indicating that the trajectory responses are not sufficiently consistent with the intended high-level decisions.

\section{The Proposed Framework}

To improve this situation, we design an architecture to introduce three novel modules:
\begin{subequations}
\begin{align}
\hat{D}_{i} &= \Phi_{\mathrm{LCDM}}(T_i),\\
U_i &= \Phi_{\mathrm{OBA}}(\hat{D}_{i}, H_i), \\
\Delta P_i &= \Phi_{\mathrm{STR}}(H_i, P_i, U_i)
\end{align}
\end{subequations}
where $\Phi_{\mathrm{LCDM}}$ jointly considers geometric and braking-aware safety criteria to reduce false-positive consensus and produce a safer decision $\hat{D}_i$. $\Phi_{\mathrm{OBA}}$ aligns the high-level decision semantics with the corresponding stages of the future trajectory, producing boundary-aligned semantic guidance $U_i$. $\Phi_{\mathrm{STR}}$ then converts the aligned semantics into waypoint-level residual corrections $\Delta P_i$ for faithful decision execution. In this way, the final trajectory is obtained by refining the base trajectory as $\hat{P}_i=P_i+\Delta P_i$. As illustrated in Fig.~\ref{Fig-all}, the overall framework first encodes sensor observations into BEV perception features $F_i$. Meanwhile, navigation instructions, ego states, and inter-agent interaction information are converted into a semantic representation $T_i$.


\subsection{LCDM module}
For generating high-level cooperative decisions, we follow the literature to use a Negotiator-Evaluator paradigm~\cite{colmdriver} in LCDM. The negotiator generates candidate decisions based on the semantic representation, while the evaluator assesses each candidate and guides the negotiation process. 
However, the original evaluator mainly focuses on whether a consensus can be reached, while overlooking whether the generated decision is dynamically executable under vehicle constraints. Specifically, vehicle inertia and braking limitations prevent the low-level planner from instantaneously recognizing high-level intentions. Consequently, even a decision with strong  consensus may introduce safety risks in execution. As shown in Fig.~\ref{fig_d} (left),  this issue is prevalent in LLM-based multi-vehicle cooperative driving but has not received sufficient attention.
To address this  issue, we propose a  simple yet effective dual-constraint safety evaluation mechanism that jointly considers the distance-based safety score and the braking-aware safety score. 

\textbf{Distance-based safety score.}
For each candidate decision, the planner rolls out the future waypoints of all involved vehicles. For each vehicle pair $(i,j)$, we compute the minimum synchronized waypoint distance over the prediction horizon:
\begin{equation}
d_{ij}^{\min}
=
\min_{t}
\left\|
\mathbf{p}_i^t-\mathbf{p}_j^t
\right\|_2 .
\end{equation}
where $t\in\{1,\ldots,L\}$ denotes the future waypoint index, and $\mathbf{p}^t$ denotes the predicted 2D position of vehicle at timestep $t$.
The distance-based safety score is defined as:
\begin{equation}
S_{\mathrm{dist}}^{ij}
=
\sigma
\left(
d_{ij}^{\min}-d_0
\right),
\end{equation}
where $\sigma(\cdot)$ denotes the sigmoid function used to ensure $S_{\mathrm{dist}}$ to be within $[0, 1]$ and $d_0$ is the
safety-distance threshold to be preset. A smaller minimum distance results in a lower safety score, indicating a higher collision risk.

\textbf{Braking-aware Safety Score.}
To account for vehicle dynamics during execution, we introduce a braking-aware safety score based on the classical stopping-distance model
\footnote{The detailed formulation of braking distance estimation based on vehicle dynamics is provided in the Appendix.} 
in  autonomous driving ~\cite{rrs}. For each vehicle pair $(i,j)$, the model estimates a velocity-dependent safety distance \color{black}$d_{\mathrm{vds}}^{ij}$ \color{black} according to the predicted speeds and braking capabilities of the two vehicles. We define the braking-aware safety score as: \color{black}
\begin{equation}
S_{\mathrm{brk}}^{ij}
=
\sigma
\left(
d_{ij}^{\min}
-
d_{\mathrm{vds}}^{ij}
\right).
\end{equation} \color{black}
A candidate trajectory receives a lower score when the predicted inter-vehicle distance $d_{ij}^{\mathrm{min}}$ is insufficient for safe braking.
Finally, we take a conservative judgment of safety  as:
\begin{equation}
S_{\mathrm{safe}}
=
\min
\left(
S_{\mathrm{dist}}^{ij},
S_{\mathrm{brk}}^{ij}
\right).
\end{equation}
Through this dual-constraint evaluation, LCDM favors consensus decisions $\hat{D}_i$ that satisfy both geometric separation and domain safety requirement, thereby improving safety during closed-loop execution.

\subsection{OBA Module}

Although the high-level decision $\hat{D}_i$ specifies the desired driving behavior, it lacks an explicit correspondence with the execution stages of the future trajectory. Without such stage-wise alignment, the low-level planner may fail to faithfully realize the cooperative decision, resulting in inconsistent trajectory execution, as shown in the right panel of Fig.~\ref{fig_d}. To address this issue, we formulate the alignment between high-level decisions and low-level trajectories as an execution stage's  boundary prediction problem. Considering that vehicle behaviors usually evolve progressively abruptly, we decompose each high-level decision into an ordered sequence of sub-decisions:
$\mathcal{D}_i
=
[d_i^1,d_i^2,\ldots,d_i^n],$
where each sub-decision corresponds to one execution stage of the future
trajectory. For example, a \textsc{Stop} decision can be naturally represented as  a sequence of:
$[\textsc{Keep},\textsc{Slower},\textsc{Stop}]$
which describes the progressive transition from maintaining the current speed to deceleration and final stopping. The overall alignment process is illustrated in the OBA module of  Fig.~\ref{Fig-all}.

To explicitly align the $n$ ordered sub-decisions with their corresponding stages in the low-level trajectory, we design a stage boundary prediction module $\Phi_{\mathrm{boundary}}$, which predicts the $(n-1)$ internal boundaries that partition the future trajectory into $n$ execution stages.
Specifically, each sub-decision $d_i^k$ is first mapped into a learnable semantic embedding:
$\mathbf{e}_i^k
=
E_{\mathrm{sub}}
\left(
d_i^k
\right)$. 
The trajectory feature $H_i$ and all sub-decision embeddings are then fed into a lightweight MLP-based boundary prediction module. This module first predicts the lengths of the execution stages and obtains the execution stage boundaries through cumulative summation:
\begin{equation}
\left[
b_i^1,\ldots,b_i^{n-1}
\right]
=
\Phi_{\mathrm{boundary}}
\left(
H_i,
\mathbf{e}_i^1,\ldots,\mathbf{e}_i^n
\right),
\end{equation}
where $b_i^k$ denotes the boundary between the $k$-th and $(k+1)$-th execution stages.

Once the execution boundaries are obtained, we assign the weight to each waypoint to indicate the extent that this waypoint belongs to each stage. We  define two virtual boundaries as
$b_i^0=-\infty$ and $b_i^n=+\infty$. For the $k$-th stage, the assignment weight to the $t$-th waypoint  is defined as:
\begin{equation}
\small
M_i^{t,k}
=
\sigma
\left(
\frac{t-b_i^{k-1}}{\rho}
\right)
-
\sigma
\left(
\frac{t-b_i^{k}}{\rho}
\right),
\quad
k\in\{1,\ldots,n\},
\end{equation}
where $M_i^{t,k}$ denotes the assignment weight between the $t$-th waypoint and the $k$-th execution stage,
$\rho$ controls the boundary transition sharpness, $\sigma \left( \cdot \right)$ is the sigmoid function.

\color{black}
At last, the  boundary-aligned semantic guidance for the $t$-th waypoint is computed as:
$
\mathbf{u}_i^t
=
\sum_{k=1}^{n}
M_i^{t,k}\mathbf{e}_i^k
$,
where $\mathbf{u}_i^t$ denotes the weighted combination of the semantic guidance received by the $t$-th waypoint from each sub-decision, and $U_i
=
\{\mathbf{u}_i^t\}_{t=1}^{L}$ represents the sequence of aligned semantic guidance over the future waypoint horizon. The resulting guidance $U_i$ is fed into STR for trajectory refinement. \color{black}

\begin{figure}[t]
\centering
\includegraphics[width=1\columnwidth]{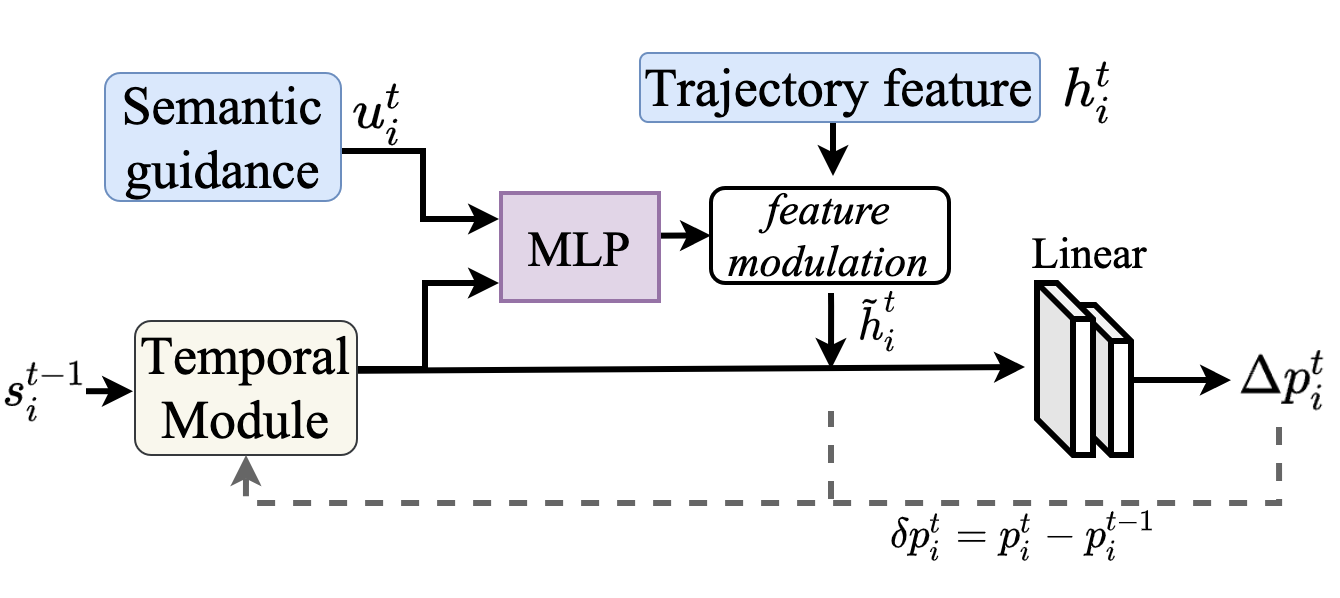} 
\caption{Boundary aligned semantic guidance for trajectory refinement.}
\label{Fig-guiding}
\end{figure}

\subsection{STR Module}
After obtaining the aligned semantic guidance $U_i$, STR refines the initial trajectory by injecting $U_i$ into the trajectory generation process. The aligned guidance provides waypoint-level decision cues, enabling the planner to adjust the trajectory according to high-level consensus.
Since each waypoint influences the refinement of subsequent waypoints, we
introduce a GRU-based \cite{GRU} temporal module to preserve the sequential dependencies
along the future trajectory, as shown in Fig.~\ref{Fig-guiding}.
First, at timestep $t$, the boundary-aligned semantic guidance $\mathbf{u}_{i}^{t}$ is fused with the temporal hidden state $\mathbf{s}_{i}^{t}$ to
generate a semantic control vector:
$
\mathbf{c}_{i}^{t}
=
\mathrm{MLP}
\left(
[
\mathbf{u}_{i}^{t};
\mathbf{s}_{i}^{t-1}
]
\right).
$
The semantic control vector $\mathbf{c}_{i}^{t}$ provides sub-decision-aware guidance for trajectory refinement. 
It is then used to modulate the original trajectory feature $\mathbf{h}_{i}^{t}$ and obtain the refined trajectory feature:
\begin{equation}
\tilde{\mathbf{h}}_{i}^{t}
=
f_m
\left(
\mathbf{h}_{i}^{t},
\mathbf{c}_{i}^{t}
\right).
\end{equation}
where $f_m(\cdot)$ denotes the semantic feature modulation module, which injects
the current semantic decision $c_i^t$ into the trajectory feature through feature-wise scaling and shifting.

Subsequently, we combine the modulated trajectory feature with the previous
hidden state $\mathbf{s}_{i}^{t-1}$ to form a rich representation that contains both trajectory
context and semantic execution history. This joint representation is then fed
into a linear layer to predict the residual correction:
\begin{equation}
\small
\Delta \mathbf{p}_{i}^{t}
=
\mathrm{Linear}
\left(
\mathrm{MLP}_{j}
\left(
[
\tilde{\mathbf{h}}_{i}^{t};
\mathbf{s}_{i}^{t-1}
]
\right)
\right).
\end{equation}
Finally, the predicted residual correction $\Delta \mathbf{p}_{i}^{t}$ is added
to the original waypoint $\mathbf{p}_{i}^{t}$ to obtain the refined waypoint:
$\hat{\mathbf{p}}_{i}^{t}
=
\mathbf{p}_{i}^{t}
+
\Delta \mathbf{p}_{i}^{t}.
$

\begin{table*}[t]
\centering
\caption{Driving performance in the CARLA closed-loop simulator
\textbf{without} traffic participants. CoDriveD2T achieves the 
highest success rate in challenging interactive driving scenarios.}
\label{tab:v2xverse_without_traffic}
\renewcommand{\arraystretch}{1.25}
\resizebox{\textwidth}{!}{
\begin{tabular}{l|cccc|cccc|cccc|cccc}
\hline
\multicolumn{17}{c}{Without Traffic Participants} \\ 
\hline
\multirow{2}{*}{\textbf{Method}}
& \multicolumn{4}{c|}{\textbf{Total}}
& \multicolumn{4}{c|}{\textbf{Intersection Crossing (IC)}}
& \multicolumn{4}{c|}{\textbf{Lane Merging (LM)}}
& \multicolumn{4}{c}{\textbf{Lane Changing (LC)}} \\
& DS$\uparrow$ & RC$\uparrow$ & IS$\uparrow$ & SR$\uparrow$
& DS$\uparrow$ & RC$\uparrow$ & IS$\uparrow$ & SR$\uparrow$
& DS$\uparrow$ & RC$\uparrow$ & IS$\uparrow$ & SR$\uparrow$
& DS$\uparrow$ & RC$\uparrow$ & IS$\uparrow$ & SR$\uparrow$ \\ 
\hline

VAD \cite{single2}
& 25.37 & 75.00 & 0.33 & 0.02
& 15.49 & 54.72 & 0.29 & 0.00
& 37.24 & 92.85 & 0.40 & 0.05
& 17.93 & 76.00 & 0.26 & 0.00 \\

UniAD \cite{single4}
& 35.17 & 88.30 & 0.38 & 0.11
& 37.24 & 91.63 & 0.41 & 0.11
& 42.50 & 84.41 & 0.47 & 0.15
& 12.19 & 90.57 & 0.12 & 0.00 \\

TCP \cite{TCP}
& 73.68 & 90.54 & 0.82 & 0.50
& 77.64 & 82.83 & 0.94 & 0.50
& 82.18 & 95.18 & 0.86 & 0.70
& 43.52 & 96.30 & 0.45 & 0.00 \\

LMDriver \cite{lmdrive}
& 48.83 & 58.02 & 0.85 & 0.20
& 44.72 & 57.94 & 0.79 & 0.17
& 60.88 & 69.43 & 0.86 & 0.30
& 27.96 & 29.70 & \textbf{0.95} & 0.00 \\ 
\hline

CoDriving \cite{CoDriving}
& 74.13 & \textbf{96.31} & 0.76 & 0.57
& 66.32 & 90.57 & 0.71 & 0.61
& 96.18 & 100.00 & 0.96 & 0.75
& 36.57 & \textbf{100.00} & 0.37 & 0.00 \\

Rule-based \cite{colmdriver}
& 78.38 & 91.85 & 0.80 & 0.72
& 80.06 & \textbf{95.93} & 0.81 & 0.72
& 94.44 & 100.00 & 0.94 & 0.90
& 34.43 & 62.29 & 0.42 & 0.25 \\

Colmdriver \cite{colmdriver}
& 88.53 & 94.05 & 0.90 & 0.80
& 82.07 & 88.78 & 0.86 & 0.72
& 98.27 & 99.93 & 0.98 & \textbf{0.92}
& 59.21 & 82.50 & 0.60 & 0.50 \\

CoDriveD2T (Ours)
& \textbf{91.87} & 94.66 & \textbf{0.96} & \textbf{0.84}
& \textbf{91.45} & 93.81 & \textbf{0.96} & \textbf{0.83}
& \textbf{98.60} & \textbf{100.00} & \textbf{0.99} & 0.90
& \textbf{75.99} & 83.23 & 0.89 & \textbf{0.75} \\ 
\hline
\end{tabular}
}
\end{table*}

\begin{table*}[t]
\caption{Driving performance in CARLA closed-loop simulator \textbf{with} traffic participants. } 
\renewcommand{\arraystretch}{1.25}
\resizebox{\textwidth}{!}{
\begin{tabular}{lllllllllllllllll}
\hline
\multicolumn{17}{c}{With Traffic Participants}                                                                                        \\ \hline
\multicolumn{1}{l|}{\multirow{2}{*}{\textbf{Method}}} & \multicolumn{4}{c|}{\textbf{Total}}                       & \multicolumn{4}{c|}{\textbf{ Intersection Crossing (IC)}}                          & \multicolumn{4}{c|}{\textbf{Lane Merging (LM)}}                           & \multicolumn{4}{c}{\textbf{Lane Changing (LC)}}      \\
\multicolumn{1}{l|}{}                        & {DS↑}   & {RC↑}   & {IS↑}  & \multicolumn{1}{l|}{{SR↑}}  & {DS↑}   & {RC↑}   & {IS↑}  & \multicolumn{1}{l|}{{SR↑}}  & {DS↑}   & {RC↑}    & {IS↑}  & \multicolumn{1}{l|}{{SR↑}}  & {DS↑}   & {RC↑}   & {IS↑}  & {SR↑}  \\ \hline
\multicolumn{1}{l|}{VAD \cite{single2}}                     & 25.18 & 75.66 & 0.31 & \multicolumn{1}{l|}{0.02} & 22.13 & 61.31 & 0.32 & \multicolumn{1}{l|}{0.00} & 35.10 & 88.23  & 0.39 & \multicolumn{1}{l|}{0.05} & 7.24  & 76.56 & 0.09 & 0.00 \\
\multicolumn{1}{l|}{UniAD \cite{single4}}                   & 37.13 & 88.71 & 0.41 & \multicolumn{1}{l|}{0.11} & 37.45 & 83.52 & 0.44 & \multicolumn{1}{l|}{0.06} & 48.29 & 91.33  & 0.52 & \multicolumn{1}{l|}{0.20} & 8.48  & 93.82 & 0.09 & 0.00 \\
\multicolumn{1}{l|}{TCP \cite{TCP}}                     & 74.18 & 91.21 & 0.82 & \multicolumn{1}{l|}{0.48} & 76.26 & 84.62 & 0.91 & \multicolumn{1}{l|}{0.44} & 86.59 & 95.00  & 0.91 & \multicolumn{1}{l|}{0.65} & 38.50 & 96.56 & 0.40 & 0.13 \\
\multicolumn{1}{l|}{LMDriver \cite{lmdrive}}                & 49.95 & 61.61 & 0.84 & \multicolumn{1}{l|}{0.13} & 47.65 & 59.34 & 0.81 & \multicolumn{1}{l|}{0.00} & 54.12 & 67.10  & 0.85 & \multicolumn{1}{l|}{0.20} & 44.69 & 53.02 & 0.87 & 0.25 \\ \hline
\multicolumn{1}{l|}{CoDriving \cite{CoDriving}}               & 64.50 & 93.58 & 0.67 & \multicolumn{1}{l|}{0.47} & 54.64 & 88.08 & 0.59 & \multicolumn{1}{l|}{0.33} & 88.07 & 96.55  & 0.91 & \multicolumn{1}{l|}{0.73} & 27.78 & 98.51 & 0.28 & 0.13 \\
\multicolumn{1}{l|}{Rule-based \cite{colmdriver}}                & 69.71 & 87.35 & 0.75 & \multicolumn{1}{l|}{0.57} & 66.05 & 88.48 & 0.72 & \multicolumn{1}{l|}{0.50} & 90.72 & 97.72  & 0.93 & \multicolumn{1}{l|}{0.80} & 25.44 & 58.38 & 0.38 & 0.13 \\ 
\multicolumn{1}{l|}{Colmdriver \cite{colmdriver}}              & 77.09 & 92.02 & 0.80 & \multicolumn{1}{l|}{0.63} & \textbf{63.06} & 82.55 & \textbf{0.70} & \multicolumn{1}{l|}{0.44} & 94.00 & 100.00 & 0.94 & \multicolumn{1}{l|}{0.85} & 66.38 & \textbf{93.41} & 0.68 & 0.50 \\
\multicolumn{1}{l|}{CoDriveD2T (Ours)}                  & \textbf{79.34} & \textbf{92.08} & \textbf{0.80} & \multicolumn{1}{l|}{\textbf{0.76}} & 61.32 & \textbf{85.74} & 0.63 & \multicolumn{1}{l|}{\textbf{0.56}} & \textbf{100.00} & \textbf{100.00} & \textbf{1.00} & \multicolumn{1}{l|}{\textbf{1.00}}  & \textbf{68.24} & 86.56 & \textbf{0.69} & \textbf{0.63}\\ \hline
\end{tabular}
}
\label{Tab-all2}
\end{table*}

\subsection{Loss Design}

Our training objective consists of three components: the waypoint prediction loss $\mathcal{L}_{wp}$, the execution stage boundary prediction loss $\mathcal{L}_{bd}$, and the decision-motion alignment loss $\mathcal{L}_{dm}$.
The waypoint prediction loss is defined as:
\begin{equation}
\small
\mathcal{L}_{wp}
=
\sum_{t=1}^{L}
\mathrm{SmoothL1}
\left(
wp_t,
wp_t^{*}
\right),
\end{equation}
where $wp_t$ and $wp_t^{*}$ denote the predicted waypoint and the expert waypoint at the $t$-th future step.

Note that the information on the boundaries of execution stages are unavailable in expert trajectories. To handle this, we construct weak pseudo-boundary labels from expert trajectories. Specifically, the expert waypoints are first converted into a velocity profile. Then, from all  boundary configuration that partition the prediction horizon into $n$ ordered stages, we identify the boundaries whose stage-wise velocity trends best match the ordered sub-decision semantics. The pseudo-boundaries are obtained as:
\begin{equation}
\small
(\hat{b}_1,\ldots,\hat{b}_{n-1})
=
\arg\min_{1\leq b_1<\cdots<b_{n-1}<L}
\sum_{k=1}^{n}
\mathcal{C}
\left(
v_{\mathcal{I}_k},
d_i^k
\right),
\end{equation}
where $\mathcal{I}_k$ denotes the waypoint interval of the $k$-th stage defined by a candidate boundary configuration, $v_{\mathcal{I}_k}$ represents the expert velocity profile within this interval, and $\mathcal{C}(\cdot)$ is a rule-based semantic matching cost \footnote{The detailed formulations of the rule-based semantic matching cost and the decision-specific penalty are provided in the Appendix.}.  It penalizes velocity trends that contradict the assigned sub-decision,
such as acceleration under \textsc{Slower} or failure to stop under
\textsc{Stop}.
The boundary prediction loss is then defined as:
\begin{equation}
\small
\mathcal{L}_{bd}
=
\mathrm{SmoothL1}
\left(
\frac{{b}_i}{L},
\frac{\hat{{b}}_i}{L}
\right),
\end{equation}
where ${b}_i$ and $\hat{{b}}_i$ denote the predicted boundaries and the pseudo-boundary labels, respectively. The normalization by $L$ ensures that the boundary regression is independent of the waypoint prediction horizon. 

For decision-motion alignment, we impose a semantic constraint on the predicted speed profile. Given the predicted waypoint sequence, the speed at
each future step is derived as:
$
v_t=
\|\mathbf{p}_i^t-\mathbf{p}_i^{t-1}\|_2/\Delta t
$. 
We  compare the predicted speed $v_t$ with the current ego speed $v_0$ and define the speed ratio as:
$r_t=v_t/{v}_0$, 
which measures the relative speed variation. Different consensus decisions
$D_i$ correspond to different desired ranges of $r_t$.
The decision-motion alignment loss is defined as:
\begin{equation}
\small
\mathcal{L}_{\mathrm{dm}}
=
\frac{1}{|\mathcal{T}|}
\sum_{t\in\mathcal{T}}
\Phi_{D_i}(r_t,v_t),
\end{equation}
where $\mathcal{T}$ denotes the selected future timesteps and
$\Phi_{D_i}(\cdot)$ denotes the decision-specific penalty function $^2$. 
Therefore, the overall loss is defined as:
\begin{equation}
\small
\mathcal{L}
=
\mathcal{L}_{wp}
+
\lambda_b
\mathcal{L}_{bd}
+
\lambda_d
\mathcal{L}_{dm},
\end{equation}
where $\lambda_b$ and $\lambda_d$ control the strengths of boundary supervision and decision-motion alignment, respectively.

\section{Experiments}
\subsection{Experimental Setup} 

Our method is evaluated in a closed-loop setting using the CARLA simulator
\cite{carla} version 0.9.10. PointPillars~\cite{pointpillars} is deployed for
low-level point cloud encoding. For OBA and STR, we empirically set the number
of sub-decisions to $n=3$ according to common driving behaviors, and set the
transition sharpness to $\rho=1.0$. The trajectory planner predicts $L=20$
future waypoints at 5 Hz. The loss weights are set as
$\lambda_b=1.0$ and $\lambda_d=0.5$, and the decision-trajectory alignment is
computed at $\mathcal{T}=\{5,10,15,20\}$. The waypoint planner is trained on the V2Xverse  platform~\cite{CoDriving} with expert trajectories as supervision. \color{black}
The trajectory planner is trained with AdamW \cite{adamw} using an initial learning rate of $2\times10^{-4}$ and a cosine annealing scheduler. Training is conducted on six NVIDIA RTX 4090 GPUs with a batch size of 8 per GPU, using the same random seed as CoLMDriver. 

To comprehensively evaluate system performance, we report four commonly used
closed-loop driving metrics: Driving Score (DS), Route Completion (RC),
Infraction Score (IS), and Success Rate (SR). DS jointly considers route
completion and safety infractions, RC measures the completed route ratio, IS
evaluates driving safety by penalizing traffic violations, and SR represents the percentage of successfully completed episodes.

\subsection{Quantitative Results of Closed-loop driving}

Table~\ref{tab:v2xverse_without_traffic} reports the performance comparison of CoDriveD2T on three interactive driving scenarios. 
Compared with the best performing baseline CoLMDriver, CoDriveD2T achieves the highest driving score across all interactive scenarios. 
Specifically, it improves the overall driving score by 3.34\% (91.87\% vs. 88.53\%), achieves a 9.38\% gain in the IC scenario (91.45\% vs. 82.07\%), and shows the most significant improvement in the challenging LC scenario, with a 16.78\% increase (75.99\% vs. 59.21\%). 
Other baselines exhibit clear limitations. 
For instance, LMDriver achieves relatively high safety performance in the LC scenario, but suffers from low Route Completion and Success Rate, due to its overly conservative policy that prevents effective multi-agent interaction. Although CoDriving achieves high Route Completion, it incurs a higher collision rate, indicating a lack of effective safety constraints.
In contrast, CoDriveD2T simultaneously improves safety and efficiency, effectively reducing the mismatch between high-level consensus and low-level trajectory execution.
We further evaluate robustness under dynamic traffic participants, including
pedestrians and cyclists.  As reported in Table~\ref{Tab-all2}, although dynamic agents introduce additional interaction uncertainty and degrade overall performance, CoDriveD2T maintains competitive results, demonstrating robustness in complex interactive scenarios.

\begin{figure}[t]
\centering
\subfigure{
    \includegraphics[
        width=0.49\linewidth,
        height=3.5cm
    ]{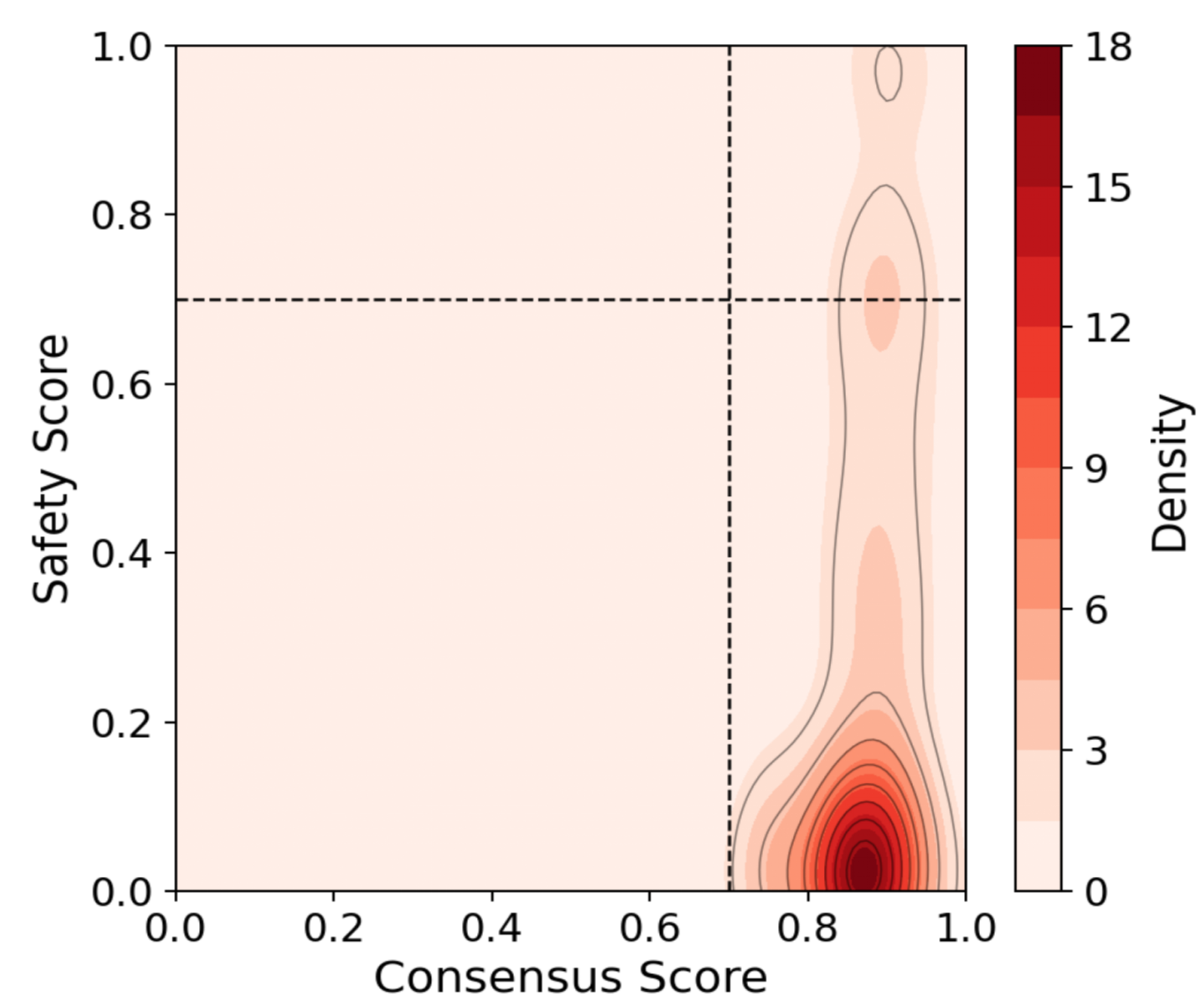}
}
\subfigure{
    \includegraphics[
        width=0.45\linewidth,
        height=3.5cm
    ]{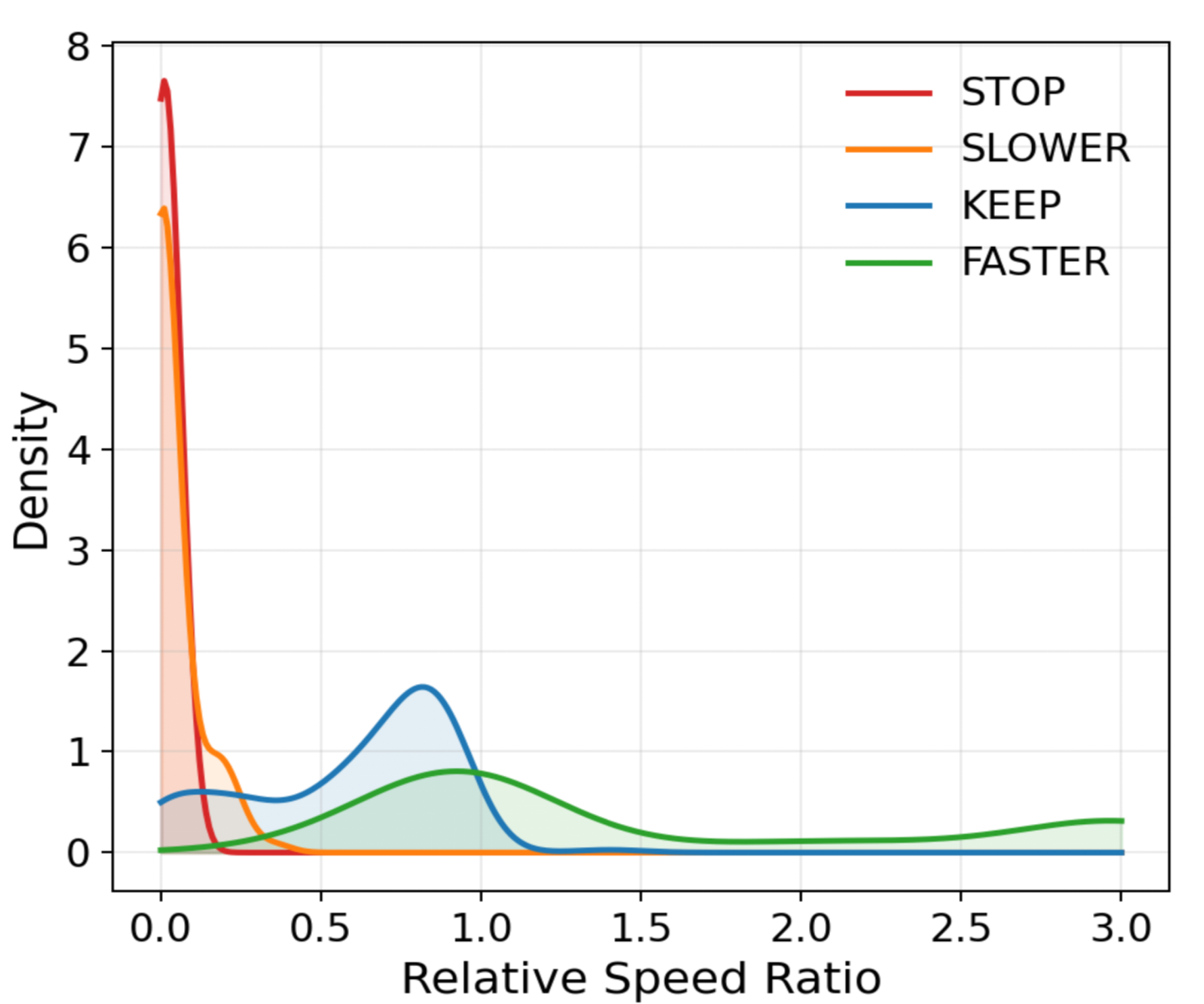}
}
\vspace{-0.3cm}
\caption{Left: High consensus yet low safety closed-loop execution.
Right: Decision inconsistent speed distributions. }
\label{fig_d}
\end{figure}

\begin{figure}[t]
\centering
\includegraphics[width=1\columnwidth]{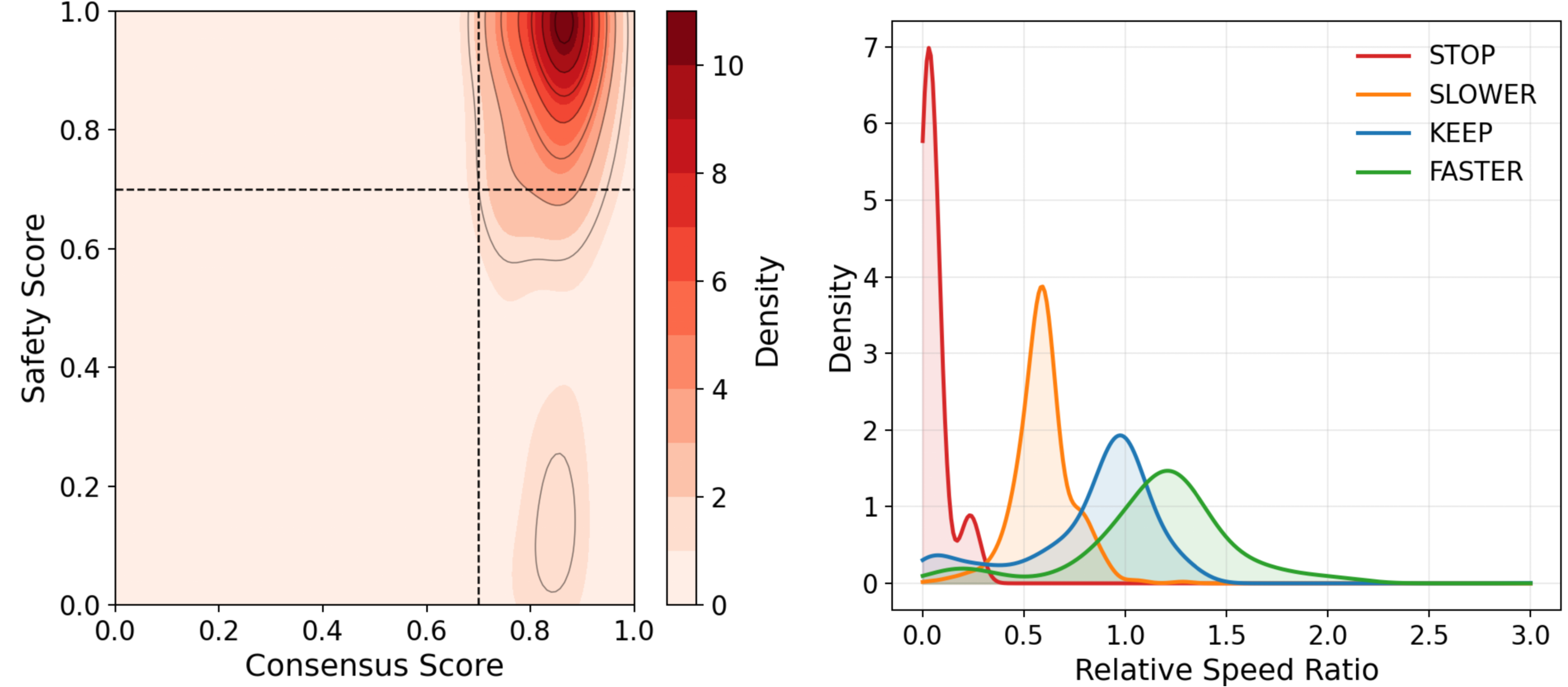} 
\caption{Closed-loop analysis of score distributions and speed patterns. CoDriveD2T achieves safer decisions and stronger consensus-to-execution consistency.}
\label{Fig-Distribution}
\end{figure}








\begin{figure}[t]
\centering
\includegraphics[width=1\columnwidth]{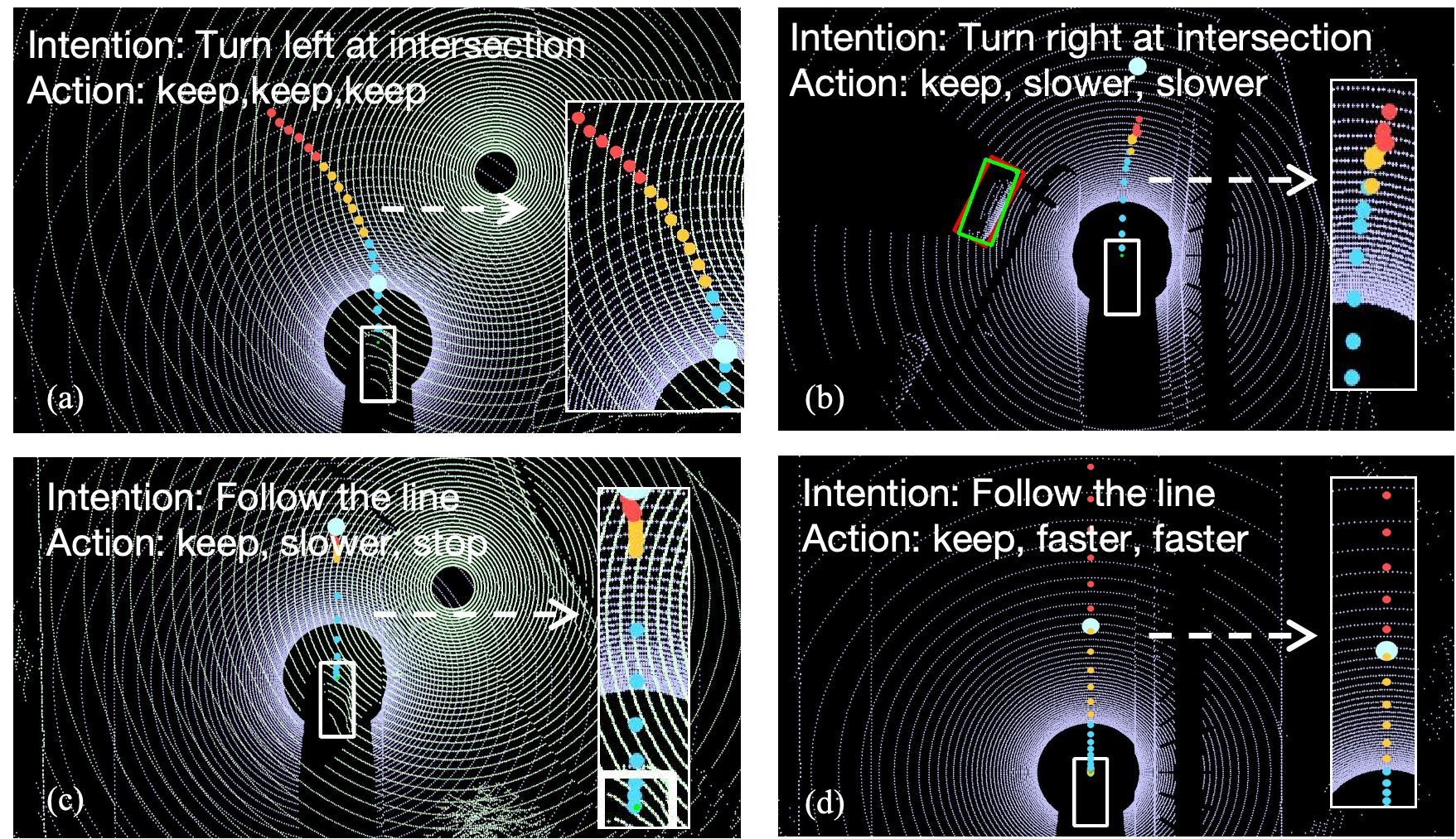} 
\caption{Visualization of OBA between Sub-Decisions and Trajectory Segments.}
\label{Fig-boundary}
\end{figure}

\color{black}
\subsection{Qualitative evaluation}
\textbf{Visualization.}
Fig.~\ref{Fig-boundary} illustrates the alignment between high-level sub-decisions and the generated trajectory segments. The trajectory is
partitioned into three segments according to the predicted boundaries $b_1$ and $b_2$, where the blue, yellow, and red segments correspond to different sub-decisions, respectively.  In general, the spacing between consecutive waypoints reflects the vehicle motion pattern: approximately uniform spacing indicates maintaining speed, denser waypoint distribution corresponds to deceleration, and sparser waypoint distribution indicates acceleration. The visualization shows that the predicted segment boundaries closely align with the transitions of the high-level sub-decisions, demonstrating that OBA effectively establishes stage-wise alignment between decision semantics and trajectory execution.

\textbf{Consensus-to-Execution Gap Analysis.}
To verify that CoDriveD2T mitigates the consensus-to-execution gap, we analyze
closed-loop behaviors in Fig.~\ref{Fig-Distribution}.
Compared with Fig.~\ref{fig_d}, the joint distribution between consensus scores and execution safety scores shifts toward the high-consensus and high-safety region. This indicates that the decisions generated by LCDM are more likely to remain safe during actual execution, demonstrating that the proposed dual-constraint evaluation mechanism effectively reduces false-positive consensus.
Moreover, the right panel of Fig.~\ref{Fig-Distribution} shows that
CoDriveD2T generates more distinguishable and consistent speed patterns under different high-level decisions, the generated trajectories exhibit clearer correspondence between decision semantics and vehicle behaviors. This demonstrates that OBA and STR effectively ground high-level decisions into trajectory execution, thereby improving the consistency between high-level intentions and low-level behaviors.
Overall, these results demonstrate that CoDriveD2T effectively reduces both unsafe consensus and execution inconsistency.
\color{black}

\begin{table}[t]
\centering
\caption{Ablation study of CoDriveD2T. \emph{Dist:} distance-based safety score, \emph{Brk:} braking-aware safety score.}
\renewcommand{\arraystretch}{1.2}
\resizebox{\linewidth}{!}{
\begin{tabular}{c|cc|c|c|cccc}
\hline
\textbf{ID} & \multicolumn{2}{c|}{\textbf{LCDM}} & \textbf{STR} & \textbf{OBA}
& \textbf{DS$\uparrow$} & \textbf{RC$\uparrow$} & \textbf{IS$\uparrow$} & \textbf{SR$\uparrow$} \\
\cline{2-3}
 & Dist. Safe & Brk. Safe &  &  &  &  &  &  \\
\hline
1 &  &  &  &  & 47.64 & \textbf{96.43} & 0.49 & 0.13 \\
2 & \checkmark &  &  &  & 77.29 & 95.22 & 0.78 & 0.65 \\
3 & \checkmark & \checkmark &  &  & 82.02 & 92.72 & 0.84 & 0.68 \\
4 & \checkmark & \checkmark & \checkmark &  & 90.12 & 94.62 & 0.92 & 0.79 \\
5 & \checkmark & \checkmark & \checkmark & \checkmark
& \textbf{91.87} & 94.66 & \textbf{0.96} & \textbf{0.84} \\

\hline
\end{tabular}
}
\label{tab:ablation_codrive_tcp}
\end{table}

\begin{table}[t]
\centering
\caption{Failure decomposition under different module settings. Veh. Coll. denotes vehicle collisions, Off-road denotes off-road events, and Timeout denotes execution timeouts.}
\label{tab:failure_decomp}
\setlength{\tabcolsep}{2pt}
\resizebox{\linewidth}{!}{
\begin{tabular}{l|cccc}
\toprule
Method 
& Veh. Coll. $\downarrow$
& Off-road $\downarrow$
& Timeout $\downarrow$
& Failure Rate $\downarrow$ \\
\midrule

Baseline (Dist. Safe) 
& 23.42
& 1.27
& 25.95
& 28.48 \\

+ LCDM (Brk. Safe)
& 9.20
& 1.23
& 20.25
& 20.25 \\

+ STR 
& 7.36
& 1.23
& 16.56
& 17.18 \\

+OBA  
& 2.99
& 1.20
& 7.19
& 16.77 \\

\bottomrule
\end{tabular}
}
\end{table}

\begin{table}[t]
\centering
\caption{Simulation time and model complexity comparison.}
\renewcommand{\arraystretch}{1.2}
\resizebox{\linewidth}{!}{
\begin{tabular}{l|cccc|c}
\hline
Method & \multicolumn{4}{c|}{Simulation time (s)} & Params (M) \\
\cline{2-5}
       & Total $\downarrow$  & IC $\downarrow$  & LM $\downarrow$  & LC $\downarrow$  &  \\
\hline
CoLMDriver  & 31.74 & 32.93 & 26.80 & 41.44 & 6.35 \\
CoDriveD2T (Ours) & \textbf{27.56} & \textbf{28.49} & \textbf{26.10} & \textbf{29.13} & 7.94 \\
\hline
\end{tabular}
}
\label{tab:efficiency}
\end{table}

\subsection{Ablation Study}

\textbf{System Component Ablation.} 
We evaluate the contribution of each component in Table~\ref{tab:ablation_codrive_tcp}.
Without any negotiation module, vehicles suffer from severe collisions, resulting
in poor task completion performance. Introducing LCDM significantly improves
performance, and incorporating the braking-aware safety score further enhances
safety compared with using only distance-based evaluation, demonstrating the
importance of considering vehicle dynamics.
Adding STR improves the driving score by 8.1\% (90.12\% vs. 82.02\%), showing
that semantic guidance helps translate high-level decisions into trajectory
execution. Finally, incorporating OBA achieves an additional 1.75\% improvement
(91.87\% vs. 90.12\%), indicating that explicit stage-wise alignment further
strengthens the decision-to-trajectory grounding.

\color{black}
\textbf{Failure Case from closed-loop evaluation.}
As shown in Table~\ref{tab:failure_decomp}, compared with distance-based
negotiation, incorporating braking-aware modeling significantly reduces
collisions, demonstrating the importance of dynamics-aware safety evaluation.
Without OBA, STR suffers from execution failures due to the lack of explicit
decision-trajectory alignment. By integrating OBA and STR, CoDriveD2T
significantly reduces various failure cases, highlighting the importance of
stage-wise decision grounding for reliable closed-loop execution.
\color{black}

\textbf{Efficiency Analysis.}
We further analyze the closed-loop execution efficiency. Simulation time denotes the elapsed time in CARLA from route start to completion. As shown in
Table~\ref{tab:efficiency}, CoDriveD2T consistently reduces simulation time
compared with CoLMDriver across all scenarios. Specifically, the overall time is reduced from 31.74s to 27.56s, with the largest improvement observed in LC
scenarios (41.44s vs. 29.13s). These results demonstrate that CoDriveD2T achieves more efficient closed-loop driving despite a slightly larger model size (7.94M vs. 6.35M parameters).

\section{Conclusion} 
\color{black}
This paper presents CoDriveD2T, a decision-guided multi-vehicle cooperative autonomous driving framework that bridges the consensus-to-execution gap between high-level LLM-based decisions and low-level trajectory execution. CoDriveD2T achieves this goal through three modules: LCDM generates reliable cooperative decisions through multi-agent negotiation and dynamic safety-aware evaluation;
OBA explicitly aligns ordered sub-decisions with trajectory execution stages; and STR refines trajectory generation under semantic guidance to translate high-level intentions into executable trajectory. Extensive experiments in the CARLA simulation environment demonstrate that CoDriveD2T achieves superior performance in complex interactive scenarios, improving both decision safety and execution consistency.
Nevertheless, cooperative autonomous driving remains challenging in extremely crowded  interactive scenarios. In future work, we will explore more complex interactive environments with world models to further enhance the safety and reliability of autonomous driving systems. \color{black}
\newpage

\section*{Acknowledgments}
This work was Funded by Frontier Technologies R\&D Program of Jiangs under Grant No. BF2025012, and by Beijing Advanced Innovation Center for Future Blockchain and Privacy Computing. 
This work was also supported by the  China Postdoctoral Science Foundation under Grant No. 2026M791776, and by the Fundamental Research Funds for the Central Universities, Chang’an University. No. 300102376106.

\bibliography{aaai2027}

@article{huang,
  title={An object detection algorithm combining semantic and geometric information of the 3D point cloud},
  author={Huang, Zhe and Wang, Yongcai and Wen, Jie and Wang, Peng and Cai, Xudong},
  journal={Advanced Engineering Informatics},
  volume={56},
  pages={101971},
  year={2023},
  publisher={Elsevier}
}

@article{huang1,
  title={CoLMIN: LLM-based Multi-Decision Path Negotiation for Cooperative Autonomous Driving},
  author={Huang, Zhe and Fan, Zhaoxin and Wang, Shuo and Wu, Wenjun and Zhao, Xuan and Liu, Min},
  journal={IEEE Transactions on Multimedia},
  year={2026},
  publisher={IEEE}
}

@article{shuo1,
  title={Distributed relative localization algorithms for multi-robot networks: A survey},
  author={Wang, Shuo and Wang, Yongcai and Li, Deying and Zhao, Qianchuan},
  journal={Sensors},
  volume={23},
  number={5},
  pages={2399},
  year={2023},
  publisher={MDPI}
}

@article{shuo2,
  title={Aux-think: Exploring reasoning strategies for data-efficient vision-language navigation},
  author={Wang, Shuo and Wang, Yongcai and Li, Wanting and Cai, Xudong and Wang, Yucheng and Chen, Maiyue and Su, Zhizhong and Li, Deying and Fan, Zhaoxin},
  journal={Advances in Neural Information Processing Systems},
  volume={38},
  pages={30892--30916},
  year={2026}
}

@article{shuo3,
  title={Communication efficient, distributed relative state estimation in UAV networks},
  author={Wang, Shuo and Wang, Yongcai and Bai, Xuewei and Li, Deying},
  journal={IEEE journal on selected areas in communications},
  volume={41},
  number={4},
  pages={1151--1166},
  year={2023},
  publisher={IEEE}
}

@INPROCEEDINGS{wang2,
  author={Wang, Peng and Wang, Yongcai and Cao, Hualong and Chen, Wang and Li, Deying},
  booktitle={2025 IEEE/CVF International Conference on Computer Vision (ICCV)}, 
  title={LA-MOTR: End-to-End Multi-Object Tracking by Learnable Association}, 
  year={2025},
  volume={},
  number={},
  pages={12438-12448},
  doi={10.1109/ICCV51701.2025.01156}}

@inproceedings{single2,
  title={Vad: Vectorized scene representation for efficient autonomous driving},
  author={Jiang, Bo and Chen, Shaoyu and Xu, Qing and Liao, Bencheng and Chen, Jiajie and Zhou, Helong and Zhang, Qian and Liu, Wenyu and Huang, Chang and Wang, Xinggang},
  booktitle={Proceedings of the IEEE/CVF International Conference on Computer Vision},
  pages={8340--8350},
  year={2023}
}

@inproceedings{single4,
  title={Planning-oriented autonomous driving},
  author={Hu, Yihan and Yang, Jiazhi and Chen, Li and Li, Keyu and Sima, Chonghao and Zhu, Xizhou and Chai, Siqi and Du, Senyao and Lin, Tianwei and Wang, Wenhai and others},
  booktitle={Proceedings of the IEEE/CVF conference on computer vision and pattern recognition},
  pages={17853--17862},
  year={2023}
}

@article{CoDrivingLLM,
  title={Towards interactive and learnable cooperative driving automation: a large language model-driven decision-making framework},
  author={Fang, Shiyu and Liu, Jiaqi and Ding, Mingyu and Cui, Yiming and Lv, Chen and Hang, Peng and Sun, Jian},
  journal={IEEE Transactions on Vehicular Technology},
  year={2025},
  publisher={IEEE}
}

@inproceedings{l1,
  title={Roco: Robust cooperative perception by iterative object matching and pose adjustment},
  author={Huang, Zhe and Wang, Shuo and Wang, Yongcai and Li, Wanting and Li, Deying and Wang, Lei},
  booktitle={Proceedings of the 32nd ACM International Conference on Multimedia},
  pages={7833--7842},
  year={2024}
}

@article{colmdriver,
  title={CoLMDriver: LLM-based Negotiation Benefits Cooperative Autonomous Driving},
  author={Liu, Changxing and Liu, Genjia and Wang, Zijun and Yang, Jinchang and Chen, Siheng},
  journal={arXiv preprint arXiv:2503.08683},
  year={2025}
}

@article{CoDriving,
  title={Towards collaborative autonomous driving: Simulation platform and end-to-end system},
  author={Liu, Genjia and Hu, Yue and Xu, Chenxin and Mao, Weibo and Ge, Junhao and Huang, Zhengxiang and Lu, Yifan and Xu, Yinda and Xia, Junkai and Wang, Yafei and others},
  journal={IEEE Transactions on Pattern Analysis and Machine Intelligence},
  year={2025},
  publisher={IEEE}
}

@article{where2comm,
  title={Where2comm: Communication-efficient collaborative perception via spatial confidence maps},
  author={Hu, Yue and Fang, Shaoheng and Lei, Zixing and Zhong, Yiqi and Chen, Siheng},
  journal={Advances in neural information processing systems},
  volume={35},
  pages={4874--4886},
  year={2022}
}

@inproceedings{lmdrive,
  title={Lmdrive: Closed-loop end-to-end driving with large language models},
  author={Shao, Hao and Hu, Yuxuan and Wang, Letian and Song, Guanglu and Waslander, Steven L and Liu, Yu and Li, Hongsheng},
  booktitle={Proceedings of the IEEE/CVF Conference on Computer Vision and Pattern Recognition},
  pages={15120--15130},
  year={2024}
}

@inproceedings{carla,
  title={CARLA: An open urban driving simulator},
  author={Dosovitskiy, Alexey and Ros, German and Codevilla, Felipe and Lopez, Antonio and Koltun, Vladlen},
  booktitle={Conference on robot learning},
  pages={1--16},
  year={2017},
  organization={PMLR}
}

@article{TCP,
  title={Trajectory-guided control prediction for end-to-end autonomous driving: A simple yet strong baseline},
  author={Wu, Penghao and Jia, Xiaosong and Chen, Li and Yan, Junchi and Li, Hongyang and Qiao, Yu},
  journal={Advances in Neural Information Processing Systems},
  volume={35},
  pages={6119--6132},
  year={2022}
}

@inproceedings{LAV,
  title={Learning from all vehicles},
  author={Chen, Dian and Kr{\"a}henb{\"u}hl, Philipp},
  booktitle={Proceedings of the IEEE/CVF Conference on Computer Vision and Pattern Recognition},
  pages={17222--17231},
  year={2022}
}

@inproceedings{UniAD,
  title={Planning-oriented autonomous driving},
  author={Hu, Yihan and Yang, Jiazhi and Chen, Li and Li, Keyu and Sima, Chonghao and Zhu, Xizhou and Chai, Siqi and Du, Senyao and Lin, Tianwei and Wang, Wenhai and others},
  booktitle={Proceedings of the IEEE/CVF conference on computer vision and pattern recognition},
  pages={17853--17862},
  year={2023}
}

@inproceedings{llm5,
  title={Lidar-llm: Exploring the potential of large language models for 3d lidar understanding},
  author={Yang, Senqiao and Liu, Jiaming and Zhang, Renrui and Pan, Mingjie and Guo, Ziyu and Li, Xiaoqi and Chen, Zehui and Gao, Peng and Li, Hongsheng and Guo, Yandong and others},
  booktitle={Proceedings of the AAAI Conference on Artificial Intelligence},
  volume={39},
  number={9},
  pages={9247--9255},
  year={2025}
}

@article{senna,
  title={Senna: Bridging large vision-language models and end-to-end autonomous driving},
  author={Jiang, Bo and Chen, Shaoyu and Liao, Bencheng and Zhang, Xingyu and Yin, Wei and Zhang, Qian and Huang, Chang and Liu, Wenyu and Wang, Xinggang},
  journal={arXiv preprint arXiv:2410.22313},
  year={2024}
}

@article{dynrsl,
  title={DynRsl-VLM: Enhancing autonomous driving perception with dynamic resolution vision-language models},
  author={Zhou, Xirui and Shan, Lianlei and Gui, Xiaolin},
  journal={arXiv preprint arXiv:2503.11265},
  year={2025}
}

@article{diffusiondrivev2,
  title={DiffusionDriveV2: Reinforcement learning-constrained truncated diffusion modeling in end-to-end autonomous driving},
  author={Zou, Jialv and Chen, Shaoyu and Liao, Bencheng and Zheng, Zhiyu and Song, Yuehao and Zhang, Lefei and Zhang, Qian and Liu, Wenyu and Wang, Xinggang},
  journal={arXiv preprint arXiv:2512.07745},
  year={2025}
}

@article{rrs,
  title={On a Formal Model of Safe and Scalable Self-driving Cars},
  author={Shai Shalev-Shwartz and Shaked Shammah and Amnon Shashua},
  journal={ArXiv},
  year={2017},
  volume={abs/1708.06374},
  url={https://api.semanticscholar.org/CorpusID:1430623}
}

@inproceedings{pointpillars,
  title={Pointpillars: Fast encoders for object detection from point clouds},
  author={Lang, Alex H and Vora, Sourabh and Caesar, Holger and Zhou, Lubing and Yang, Jiong and Beijbom, Oscar},
  booktitle={Proceedings of the IEEE/CVF conference on computer vision and pattern recognition},
  pages={12697--12705},
  year={2019}
}

@inproceedings{diffusiondrive,
  title={Diffusiondrive: Truncated diffusion model for end-to-end autonomous driving},
  author={Liao, Bencheng and Chen, Shaoyu and Yin, Haoran and Jiang, Bo and Wang, Cheng and Yan, Sixu and Zhang, Xinbang and Li, Xiangyu and Zhang, Ying and Zhang, Qian and others},
  booktitle={Proceedings of the Computer Vision and Pattern Recognition Conference},
  pages={12037--12047},
  year={2025}
}

@article{adamw,
  title={Decoupled weight decay regularization},
  author={Loshchilov, Ilya and Hutter, Frank},
  journal={arXiv preprint arXiv:1711.05101},
  year={2017}
}

@inproceedings{GRU,
  title={Learning phrase representations using RNN encoder--decoder for statistical machine translation},
  author={Cho, Kyunghyun and Van Merri{\"e}nboer, Bart and Gul{\c{c}}ehre, {\c{C}}a{\u{g}}lar and Bahdanau, Dzmitry and Bougares, Fethi and Schwenk, Holger and Bengio, Yoshua},
  booktitle={Proceedings of the 2014 conference on empirical methods in natural language processing (EMNLP)},
  pages={1724--1734},
  year={2014}
}

@article{rad,
  title={Rad: Training an end-to-end driving policy via large-scale 3dgs-based reinforcement learning},
  author={Gao, Hao and Chen, Shaoyu and Jiang, Bo and Liao, Bencheng and Shi, Yiang and Guo, Xiaoyang and Pu, Yuechuan and Li, Xiangyu and Liu, Wenyu and Zhang, Qian and others},
  journal={Advances in Neural Information Processing Systems},
  volume={38},
  pages={32551--32576},
  year={2026}
}

@inproceedings{vad,
  title={Vad: Vectorized scene representation for efficient autonomous driving},
  author={Jiang, Bo and Chen, Shaoyu and Xu, Qing and Liao, Bencheng and Chen, Jiajie and Zhou, Helong and Zhang, Qian and Liu, Wenyu and Huang, Chang and Wang, Xinggang},
  booktitle={Proceedings of the IEEE/CVF International Conference on Computer Vision},
  pages={8340--8350},
  year={2023}
}

@article{diffvla,
  title={Diffvla: Vision-language guided diffusion planning for autonomous driving},
  author={Jiang, Anqing and Gao, Yu and Sun, Zhigang and Wang, Yiru and Wang, Jijun and Chai, Jinghao and Cao, Qian and Heng, Yuweng and Jiang, Hao and Dong, Yunda and others},
  journal={arXiv preprint arXiv:2505.19381},
  year={2025}
}

@article{drivegpt4,
  title={Drivegpt4: Interpretable end-to-end autonomous driving via large language model},
  author={Xu, Zhenhua and Zhang, Yujia and Xie, Enze and Zhao, Zhen and Guo, Yong and Wong, Kwan-Yee K and Li, Zhenguo and Zhao, Hengshuang},
  journal={IEEE Robotics and Automation Letters},
  volume={9},
  number={10},
  pages={8186--8193},
  year={2024},
  publisher={IEEE}
}


\end{document}